\documentclass[a4paper,10pt,onecolumn]{article}

\usepackage[a4paper,top=4.3cm,bottom=4.3cm,left=4.8cm,right=4.8cm,
             headheight=0pt,headsep=0pt,footskip=24pt]{geometry}
\usepackage{iftex}
\usepackage{amsmath}
\usepackage{txfonts} % Times-compatible math, including bold Greek symbols
\usepackage{bm}
\newif\ifPRpreview
\ifPDFTeX
  \usepackage[T1]{fontenc}
  \usepackage[utf8]{inputenc}
  \PRpreviewtrue
\else
  \usepackage[no-math]{fontspec}
  \IfFontExistsTF{Times New Roman}{%
    \setmainfont{Times New Roman}[Ligatures=TeX]%
  }{%
    \IfFileExists{fonts/times.ttf}{%
      \setmainfont{times}[Path=fonts/,Extension=.ttf,UprightFont=times,
        BoldFont=timesbd,ItalicFont=timesi,BoldItalicFont=timesbi,Ligatures=TeX]%
    }{%
      \IfFileExists{times.ttf}{%
        \setmainfont{times}[Path=./,Extension=.ttf,UprightFont=times,
          BoldFont=timesbd,ItalicFont=timesi,BoldItalicFont=timesbi,Ligatures=TeX]%
      }{%
        \PRpreviewtrue
        \IfFontExistsTF{Liberation Serif}{\setmainfont{Liberation Serif}}%
          {\IfFontExistsTF{TeX Gyre Termes}{\setmainfont{TeX Gyre Termes}}{}}
      }%
    }%
  }
\fi

\usepackage{setspace,graphicx,booktabs,multirow,enumitem}
\usepackage{titlesec,caption,newfloat,placeins}
\usepackage[numbers,square,sort&compress]{natbib}
\usepackage{xurl}
\usepackage[unicode,hidelinks]{hyperref}
\graphicspath{{figs/}}
\ifPDFTeX\else
  \usepackage{newunicodechar}
  \newunicodechar{‑}{\mbox{-}}
\fi
\newcommand{\PRtitle}{FADGS‑PSS: Feature Augmentation on Divergent Geodesic Surface in the Pre-Shape Space}
\hypersetup{pdftitle={\PRtitle},pdfauthor={Gan Hu and Yuexing Han},
  pdfkeywords={Feature Augmentation, Deep Learning, Pre-Shape Space, Small-Sample Problems}}

\ifPRpreview
  \PackageWarningNoLine{PR}{Preview only. Use XeLaTeX with Times New Roman before submission}
  \makeatletter
  \def\@oddfoot{\normalfont\footnotesize Preview only (Times New Roman required)\hfil\thepage}
  \let\@evenfoot\@oddfoot
  \makeatother
\fi
\setlist[itemize]{leftmargin=1.65em,topsep=3pt,itemsep=0pt,parsep=0pt}
\titleformat{\section}{\normalfont\normalsize\bfseries}{\thesection.}{0.55em}{}
\titleformat{\subsection}{\normalfont\normalsize\bfseries}{\thesubsection}{0.55em}{}
\titleformat{\subsubsection}{\normalfont\normalsize\bfseries\itshape}{\thesubsubsection}{0.55em}{}
\titlespacing*{\section}{0pt}{10pt plus 2pt minus 2pt}{3pt}
\titlespacing*{\subsection}{0pt}{8pt plus 2pt minus 2pt}{2pt}
\titlespacing*{\subsubsection}{0pt}{6pt plus 2pt minus 2pt}{1pt}

\DeclareFloatingEnvironment[name=Algorithm,fileext=loa]{algorithm}
\DeclareCaptionFont{prcaption}{\footnotesize\fontsize{8}{9.6}\selectfont}
\newcommand{\PRtable}{\centering\doublespacing\normalsize\setlength{\tabcolsep}{1.5pt}}
\newcount\PRdepth
\newenvironment{algorithmic}[1][1]{%
  \PRdepth=0\relax
  \begin{enumerate}[leftmargin=1.6em,label=\arabic*.,labelsep=.35em,nosep]
}{\end{enumerate}}
\newcommand{\Require}{\item[]\hspace*{-1.6em}\textbf{Input:} }
\newcommand{\Ensure}{\item[]\hspace*{-1.6em}\textbf{Output:} }
\newcommand{\State}{\item\hspace*{\dimexpr.85em*\PRdepth\relax}\ignorespaces}
\newcommand{\For}[1]{\State\textbf{for} #1 \textbf{do}\advance\PRdepth by 1\relax}
\newcommand{\EndFor}{\advance\PRdepth by -1\relax\State\textbf{end for}}
\newcommand{\Return}{\textbf{return}\space}
\newcommand{\sep}{\unskip,\space\ignorespaces}
\renewenvironment{abstract}{\section*{Abstract}}{\par}
\newenvironment{keywords}{\smallskip\noindent\textbf{Keywords:}\space\ignorespaces}{\par}
\ifPDFTeX
  \DeclareUnicodeCharacter{2011}{\mbox{-}}
  \DeclareUnicodeCharacter{00D7}{\ensuremath{\times}}
\fi

\begin{document}
\begingroup
\centering
{\fontsize{14}{16.8}\selectfont\bfseries\PRtitle\par}
\smallskip
{\fontsize{8}{9.6}\selectfont
  \textbf{Gan Hu}\textsuperscript{a}\qquad
  \textbf{Yuexing Han}\textsuperscript{a,*}\par
  \textsuperscript{a}School of Computer Engineering and Science, Shanghai University,\\
  99 Shangda Road, Shanghai 200444, People's Republic of China\par
  \textsuperscript{*}Corresponding author: Yuexing Han
  (\href{mailto:han_yx@i.shu.edu.cn}{han\_yx@i.shu.edu.cn})\par
  Gan Hu: \href{mailto:ghu@shu.edu.cn}{ghu@shu.edu.cn}\par
  ORCID: \href{https://orcid.org/0000-0002-8265-3106}{0000-0002-8265-3106} (G. Hu)\quad
  \href{https://orcid.org/0000-0002-1170-202X}{0000-0002-1170-202X} (Y. Han)\par}
\endgroup

\begin{abstract}
While data augmentation is crucial in small-sample deep learning scenarios, existing methods often fail to produce sufficiently diverse and semantically consistent samples from limited data. 
To address the limitation, we propose a Feature Augmentation framework on Divergent Geodesic Surface in the Pre-Shape Space (FADGS-PSS) for the small-sample deep learning and machine learning.
Our method introduces a controllable divergence factor to explore regions beyond the original data distribution and increase feature diversity.
The divergence factor flexibly balances augmentation diversity and downstream confidence, which is a key trade-off in small‑sample regimes. To ensure sample quality, a dual feature selection mechanism is also designed to prune low‑confidence outliers and diversity-guided representative selection for downstream tasks. 
To the best of our knowledge, the proposed framework is the first work that systematically integrates the Geodesic surfaces with controllable divergence into general deep learning pipelines.
Extensive experiments on multiple benchmarks demonstrate that incorporating the FADGS-PSS improves the performance of various deep architectures and classifiers in small-sample scenarios and outperforms existing feature augmentation methods. Visualizations further suggest that the augmented feature vectors retain semantic information from the original samples while exhibiting greater diversity.

\end{abstract}

% \begin{highlights}
% \item A feature augmentation framework based on divergent Geodesic surfaces is proposed.
% \item A controllable divergence factor expands the range of generated feature vectors.
% \item Dual feature selection prunes outliers and retains diverse representatives.
% \item Experiments validate the method across different feature extractors and classifiers.
% \end{highlights}


\clearpage
\section{Introduction}%
Deep learning has achieved remarkable success across a wide range of fields, including computer vision \cite{xu2025edge}, natural language processing \cite{gardazi2025bert}, and materials science \cite{choudhary2022recent}. Typical deep learning models range from convolutional neural networks \cite{li2021survey} and Transformers \cite{han2022survey} to large-scale foundation models like GPT \cite{kalyan2024survey}, BERT \cite{kenton2019bert} and DeepSeek \cite{guo2025deepseek}. The performance of these models often scales with the volume of available training data. However, in many practical scenarios, such as medical image analysis and material structure characterization, collecting large amounts of high-quality labeled data is expensive or even infeasible \cite{choudhary2022recent}. The “small-sample” problem has become a critical bottleneck limiting the broader application of deep learning. To mitigate data scarcity, data augmentation has emerged as a fundamental and widely adopted technique to enhance model generalization without requiring additional labeled samples.

Traditional data augmentation methods increase data diversity by applying perturbations in the input space. Common techniques include rotation, translation, scaling, flipping, cropping, color transformations, and noise addition \cite{shorten2019survey}. Several synthesis-oriented approaches have also been proposed, such as Mix-up \cite{zhang2017mixup}, Cutout \cite{devries2017improved}, RandAugment \cite{cubuk2020randaugment}, and Automix \cite{liu2022automix}. Although these methods are easily implemented, they often fail to generate sufficiently diverse and high-quality samples, especially in small-sample scenarios. With the growing demand for generalization, data augmentation techniques have evolved along two main directions. One direction is to leverage generative models, such as GANs \cite{goodfellow2014generative}, VAEs \cite{kingma2013auto}, and diffusion models \cite{ho2020denoising}. These generative models typically require large-scale training data and often perform poorly in small-sample settings. Moreover, their opaque intermediate processes raise interpretability and safety concerns. 
The other direction performs augmentation in the feature space rather than the input space, leveraging the powerful feature extraction capabilities of large-scale models. For instance, traversing along the data manifold has been shown to increase the likelihood of encountering realistic samples in the feature space \cite{devries2017dataset}. 
Representative feature-space methods include Manifold Mix-up \cite{verma2019manifold}, SFA \cite{li2021simple}, FL-SMOTE \cite{liu2024feature}, and MoEx \cite{li2021feature}. 
Recent studies have further explored ball-based feature sampling \cite{ma2024few}, frozen feature perturbation \cite{bar2024frozen}, and class-aware covariance modeling \cite{wang2025class}. Despite these advances, generating diverse features that improve downstream performance in small-sample settings remains challenging.
Manifold-based interpolation offers a structured approach to feature generation from limited observations. In particular, the shape space theory \cite{Kendall1984} provides mathematical tools for normalization and Geodesic interpolation in the pre-shape space, which can be adapted for feature augmentation to support learning with limited data.

The shape space theory has been successfully applied in data augmentation. For instance, constructing the Geodesic curves in the pre-shape space captures underlying shape transformation patterns and improves object recognition accuracy with limited data \cite{han2010recognition}.
Subsequently, the FAGC was proposed for data augmentation by constructing the optimal Geodesic curve among multiple pre-shapes in the pre-shape space \cite{han2025fagc}. Compared with the Geodesic curves, the Geodesic surfaces allow multiple pre-shapes to contribute to each generated sample, offering greater flexibility for feature augmentation.
Several studies have explored the construction and application of the Geodesic surfaces \cite{han2014recognizing,pennec2018barycentric,paskin2022kendall,HAN2026112293}.
Early research estimated the Geodesic surface through multiple Geodesic curves, but the formulas involved are relatively complex \cite{han2014recognizing}. 
The definition of Fréchet Barycentric Subspaces (FBS) \cite{pennec2018barycentric} provided a rigorous theoretical foundation, yet it lacked a practical mechanism for data point generation.
Paskin et al. \cite{paskin2022kendall} improved the FBS method by iteratively constructing the Geodesic curves among pre-shapes, utilizing interpolation for efficient data acquisition in 3D reconstruction tasks.
The iterative approach was subsequently adapted by Han et al. \cite{HAN2026112293} for few-shot image generation, employing a Dirichlet distribution to constrain interpolation weights and ensure image stability.
While these methods have demonstrated effectiveness in their respective domains, e.g., 3D reconstruction and few-shot image generation, their application to general small‑sample deep learning scenarios remains underexplored.
In such scenarios, the need for a controllable augmentation strategy that expands the data distribution while maintaining high confidence becomes particularly critical.

\begin{figure}[!htbp]
\centering 
\includegraphics[width=\linewidth,height=.74\textheight,keepaspectratio]{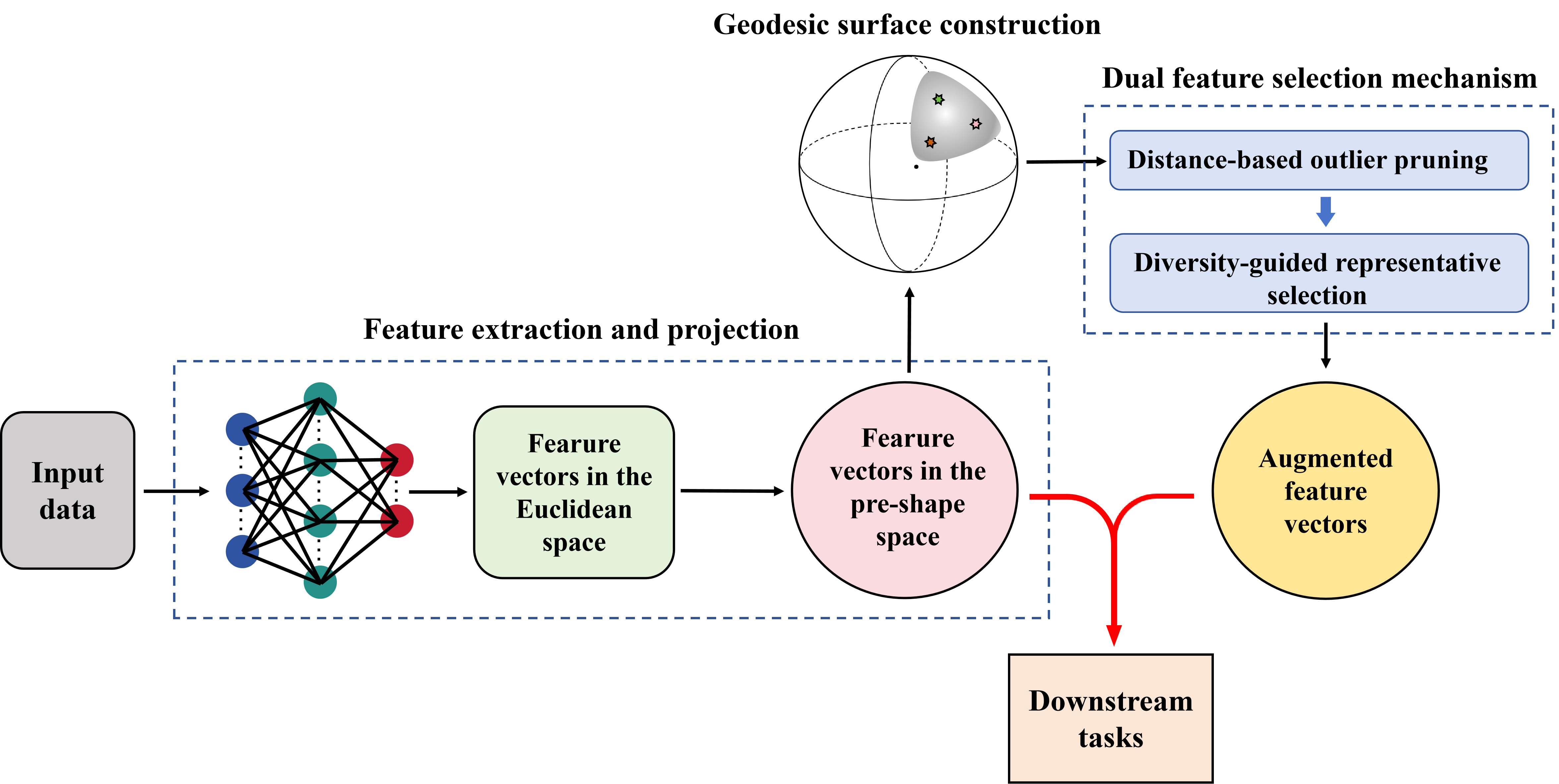}
\caption{Overview of the proposed FADGS-PSS method.}
\label{fig2}
\end{figure}

To bridge the gap and extend the Geodesic surface-based augmentation to broader deep learning tasks, we propose a Feature Augmentation method on Divergent Geodesic Surface in the Pre-Shape Space (FADGS-PSS), which incorporates a controllable divergence factor.
In the FADGS‑PSS, the divergence factor explicitly controls the deviation magnitude of augmented feature vectors from the original data distribution along the constructed Geodesic surfaces.
By calibrating the divergence, the framework maintains an optimal balance between the diversity of augmented samples and the confidence of downstream predictions.
Furthermore, a dual feature selection mechanism is designed to ensure that only high‑quality, representative augmented feature vectors are utilized for model training.
As shown in Figure~\ref{fig2}, the overall workflow of the FADGS‑PSS consists of three main steps.
Firstly, the input data is extracted as feature vectors by a feature extractor and then projected into the pre‑shape space.
Then, a divergent Geodesic surface is constructed through an iterative method that incorporates a controllable divergence factor.
Finally, a dual feature selection mechanism is applied to prune low-confidence outliers and to perform diversity-guided selection of representative, high-quality augmented feature vectors for downstream tasks.

Overall, the main contributions are summarized as follows:
\begin{itemize}
    \item A novel feature augmentation framework called FADGS-PSS is developed to improve model performance in general small-sample deep learning and machine learning scenarios.
    \item A Geodesic surface with controllable divergence is constructed, and a dual-feature selection mechanism is designed to ensure high-quality sample acquisition. 
    \item The proposed framework is demonstrated to be model-agnostic, achieving consistent performance enhancements across diverse neural architectures and classifiers in various small-sample benchmarks.
\end{itemize}

\section{The Shape Space Theory} \label{sec2}
\begin{figure}[!htbp]
\centering 
 \includegraphics[width=10cm,height=.74\textheight,keepaspectratio]{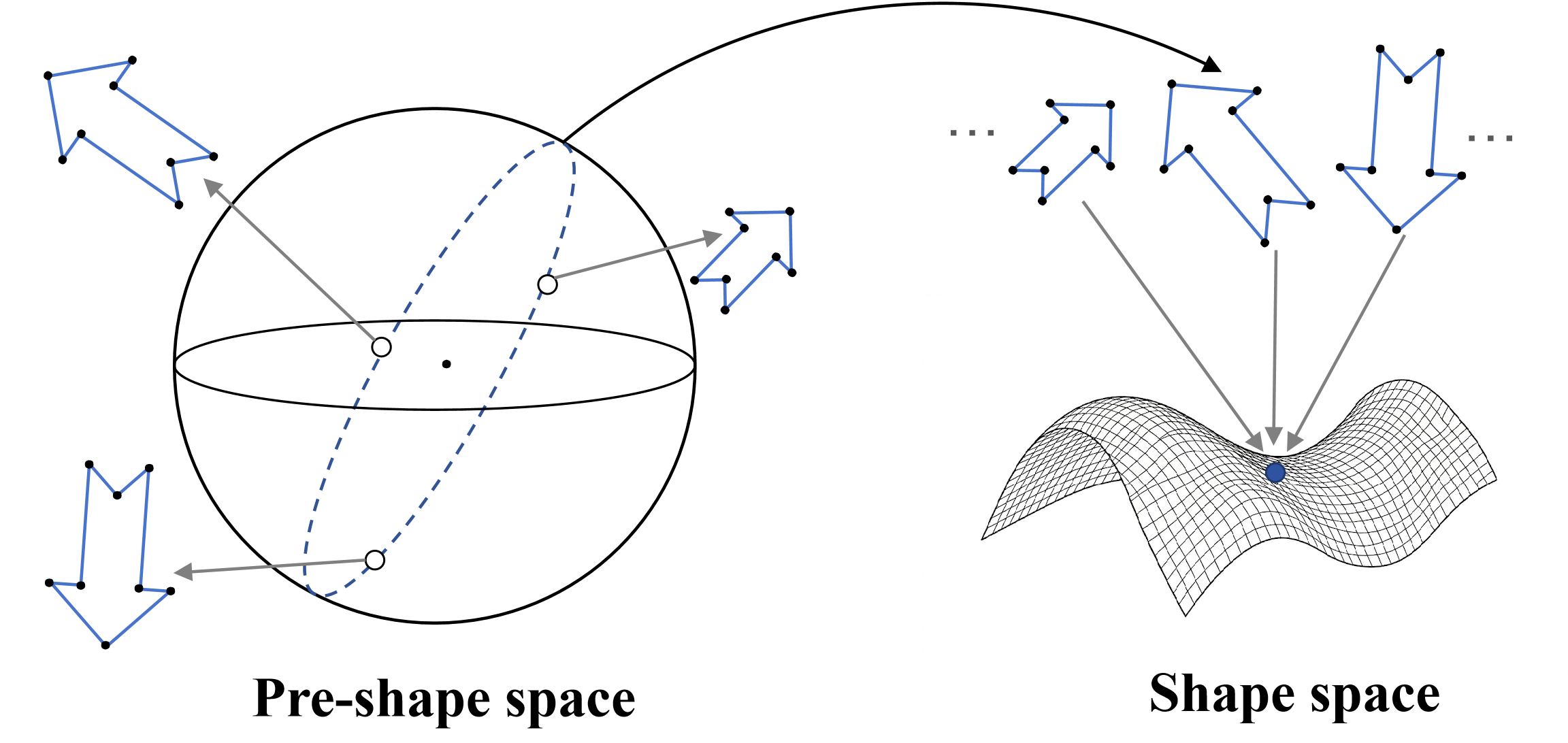}
\caption{Illustration of the pre-shape space and shape space. Pre-shapes of a shape varying in translation, scale, and orientation occupy an orbit in the pre-shape space, where each orbit corresponds to a point in the shape space.}
\label{fig8}
\end{figure}

The shape space theory, first proposed by Kendall \cite{Kendall1984}, is widely used in object recognition tasks \cite{han2010recognition,han2014recognizing} to describe the object shape and its equivalent transformations. 
The shape space theory provides an efficient mathematical tool for shape analysis by encoding shapes as geometric information that is invariant to translation, scaling, and rotation. 
As shown in Figure \ref{fig8}, after undergoing different translations, scalings, and rotations, the pre-shapes of a shape lie on an orbit in the pre-shape space, and each orbit corresponds to a point in the shape space. 
Although the shape space exhibits rotation invariance compared to the pre-shape space, the work is conducted in the computationally simpler pre-shape space due to its reduced complexity \cite{han2010recognition}. In the pre-shape space, the Geodesic curves and surfaces contain rich geometric consistency information, which can be utilized to explore potential transformation patterns for data augmentation.

Specifically, a two-dimensional shape in the Euclidean space can be represented by a set $\eta=\{(x_1,y_1), (x_2,y_2),..., (x_p,y_p)\}$ consisting of $p$ points. By removing the positional information from 
$\eta$, the centered set $\eta^{'}$ can be obtained:

\begin{align}\label{eq1}
    \eta^{'} = \{ (x_1^{'}, y_1^{'}), \ldots, (x_p^{'}, y_p^{'}) \,|\, 
    x_i^{'} = x_i - \bar{x}, y_i^{'} = y_i - \bar{y},  \, i \in [1, p] \},
\end{align}
where $\bar{x}$ and $\bar{y}$ are the mean values of $\{x_1, x_2,..., x_p\}$ and $\{y_1, y_2,..., y_p\}$, respectively. Then, the pre-shape $\tau$ of $\eta$ can be computed by:

\begin{equation}\label{eq2}
\tau = \frac{\eta^{'}}{\left\| \eta^{'} \right\|},
\end{equation}
where $\left\| \boldsymbol{\cdot} \right\|$ denotes the Euclidean norm.
In the pre-shape space, the distance between two pre-shapes is measured by the Geodesic distance on the hypersphere. Given two pre-shapes $\tau_1$ and 
$\tau_2$, their Geodesic distance can be computed as:

\begin{equation}\label{eq3}
d(\tau_1, \tau_2) = cos^{-1}(<\tau_1, \tau_2>),
\end{equation}
where $<\tau_1, \tau_2>$ represents the inner product of $\tau_1$ and $\tau_2$. The formula for the Geodesic curve between $\tau_1$ and $\tau_2$ can be expressed as \cite{han2010recognition}:

\begin{equation}
     \textit{C}_{(\tau_1,\tau_2)}(r) = (cos(r))\tau_1 + (sin(r))\frac{\tau_2-\tau_1cos(d(\tau_1,\tau_2))}{sin(d(\tau_1,\tau_2))},
\end{equation}%
where $r$ denotes the radian between $\tau_1$ and $\tau_2$, and $0\leq{r}\leq{d(\tau_1,\tau_2)}$. By selecting different values of $r$ for interpolation, new data containing transformation information between $\tau_1$ and $\tau_2$ along the Geodesic curve can be generated.

If the number of initial pre-shapes is more than 2, a Geodesic surface can be built with the Frechet barycentric subspaces (FBS). 
Given the initial pre-shapes $\boldsymbol{\tau} = \{ \tau_1, \tau_2,..., \tau_M \}$ and the random weight $\bm{\vec{\alpha}} = (\alpha_1, \alpha_2,..., \alpha_M)$, the surface $S_{FBS}(\boldsymbol{\tau}, \bm{\vec{\alpha}})$ can be calculated as:

\begin{equation}\label{eq5}
S_{FBS}(\boldsymbol{\tau}, \bm{\vec{\alpha}}) = \{ \operatorname*{argmin}_{\mu} \sum_{j=1}^{M}(\alpha_{j} \cdot d(\mu, \tau_{j}))\,|\, \sum_{j=1}^{M}\alpha_{j}\neq0 \},
\end{equation}
where $d(\cdot)$ is the Geodesic distance. Subsequently, a more practical alternative method is proposed for the surface construction \cite{paskin2022kendall, HAN2026112293}. Its main idea is to iterative construct the Geodesic curves among the initial pre-shapes and perform weighted interpolation based on the corresponding weight. Similarly, given the initial pre-shapes $\boldsymbol{\tau} = \{ \tau_1, \tau_2,..., \tau_M \}$ and the random weight $\bm{\vec{\alpha}} = (\alpha_1, \alpha_2,..., \alpha_M)$, the intermediate interpolation $\mu_m$ can be calculated as:

\begin{align}\label{eq6}
\mu_m = \{\textit{C}_{(\mu_{m-1},\tau_m)}\left(\frac{\alpha_m}{\sum_{j=1}^{m}\alpha_j}\right)\,|\, \sum_{j=1}^{m}\alpha_{j}\neq0, m \in [2,M]\},
\end{align}
where $\mu_1=\tau_1$ and $C(\cdot)$ represents the Geodesic curve. Then, the Geodesic surface $S_{CT}(\boldsymbol{\tau}, \bm{\vec{\alpha}})$ can be expressed as:

\begin{equation}
S_{CT}(\boldsymbol{\tau},\bm{\vec{\alpha}}) = \mu_M.
\end{equation}

In this work, we further generalize the construction of the Geodesic surfaces to general small-sample deep learning. Moreover, existing surface construction methods are further optimized to ensure that the surface range is controllable and encodes more transformation information.

\section{FADGS-PSS}
\begin{algorithm}[!htbp]
\normalsize\doublespacing
\caption{FADGS-PSS} \label{al1}
\label{alg:fadgs-pss}
\begin{algorithmic}[1]
\Require Training data $\boldsymbol{D}=\{D_1,\ldots,D_N\}$;
feature extractor $M_{dl}(\cdot)$; perturbation scale $\sigma\geq0$;
number of groups $L$; samples per group $T$;
retention ratio $q\in(0,1]$; number of representative samples $K$.
\Ensure Representative augmented feature set $\mathcal{R}$
containing $K$ samples.

\State Extract $\bm{F}\gets M_{dl}(\boldsymbol{D})$.
\State Expand each feature using $y=x$, then apply centering
and normalization to obtain
$\bm{\tau}=\{\tau_1,\ldots,\tau_N\}$.
\State Set $Q\gets\lfloor q \cdot T\rfloor$,
$\mathcal{S}_{L}\gets\varnothing$, and
$\mathcal{H}_{\mathrm{rb}}\gets\varnothing$.

\For{$l=1,\ldots,L$}
    \For{$t=1,\ldots,T$}
        \State Draw $\bm{\vec{\alpha}}=(\alpha_1,\ldots,\alpha_N)$
        from the Dirichlet distribution.
        \State Compute
        $\beta_n\gets\alpha_n/\sum_{j=1}^{n}\alpha_j$,
        $n=1,\ldots,N$.
        \State Draw
        $z_n\overset{\mathrm{i.i.d.}}{\sim}
        \mathcal{N}_{\mathrm{T}}(0,1,[-1,1])$.
        \State Set $\gamma_n\gets1+\sigma \cdot z_n$ and
        $w_n\gets\beta_n \cdot \gamma_n$, $n=1,\ldots,N$.
        \State Generate $\bm{\vec{s}}_t^l$ by iterative
        Geodesic interpolation using $\bm{\tau}$ and
        $\bm{\vec{w}}=(w_1,\ldots,w_N)$.
    \EndFor
    \State $\mathcal{S}_{L}\gets
    \mathcal{S}_{L}\cup
    \{\bm{\vec{s}}_1^l,\ldots,\bm{\vec{s}}_T^l\}$.
    \State Compute
    $G(\bm{\vec{s}}_t^l)\gets
    \frac{1}{T-1}\sum_{t'\ne t}
    d(\bm{\vec{s}}_t^l,\bm{\vec{s}}_{t'}^l)$
    for $t=1,\ldots,T$.
    \State Set $\phi_l$ to the $Q$-th smallest score in
    $\{G(\bm{\vec{s}}_t^l)\}_{t=1}^{T}$.
    \State $\mathcal{H}_l\gets
    \{\bm{\vec{s}}_t^l\mid
    G(\bm{\vec{s}}_t^l)\leq\phi_l,\ t=1,\ldots,T\}$.
    \State $\mathcal{H}_{\mathrm{rb}}\gets
    \mathcal{H}_{\mathrm{rb}}\cup\mathcal{H}_l$.
\EndFor

\State Select
$\bm{\vec{r}}_1\gets
\arg\max_{\bm{\vec{s}}\in\mathcal{H}_{\mathrm{rb}}}
G(\bm{\vec{s}})$
and initialize $\mathcal{R}\gets\{\bm{\vec{r}}_1\}$.
\For{$k=2,\ldots,K$}
    \State Select
    $\bm{\vec{r}}_k\gets
    \arg\max_{\bm{\vec{s}}\in
    \mathcal{H}_{\mathrm{rb}}\setminus\mathcal{R}}
    \sum_{j=1}^{k-1}d(\bm{\vec{s}},\bm{\vec{r}}_j)$.
    \State $\mathcal{R}\gets
    \mathcal{R}\cup\{\bm{\vec{r}}_k\}$.
\EndFor
\State \Return $\mathcal{R}$.
\end{algorithmic}
\end{algorithm}

The overall feature augmentation procedure of the FADGS-PSS is summarized in Algorithm~\ref{al1}. The following subsections provide detailed descriptions of its three main components: feature extraction and projection, divergent Geodesic surface construction, and dual feature selection mechanism.
\subsection{Feature Extraction and Projection}
Obtaining highly discriminative initial features from the input data is fundamental for the FADGS-PSS to function effectively. Deep learning methods can automatically learn high-level abstract features from data and demonstrate superior generalization capabilities compared to traditional manual approaches.
Thus, a pre-trained deep model $M_{dl}(\cdot)$ without its output layer is selected as the feature extractor.
Given a training dataset  $\boldsymbol{D}=\{\textit{$D_1$},...,\textit{$D_N$}\}$ containing $N$ samples, the feature vectors $\boldsymbol{F}=\{\textit{$\vec{f}_1$},...,\textit{$\vec{f}_N$}\}$ are obtained by feeding $\boldsymbol{D}$ into $M_{dl}(\cdot)$ as follows:
\begin{equation}\label{eq8}
\boldsymbol{F} =M_{dl}(\boldsymbol{D}).
\end{equation}  
According to the shape space theory, shape vertices are typically two-dimensional or three-dimensional. Therefore, it is necessary to expand the dimensions of the extracted features $\textbf{\textit{F}}$ before projecting them into the pre-shape space.
Although various dimensional expansion functions are available, experiments in the study \cite{han2025faagc} indicate negligible differences in augmentation performance among the evaluated functions. Therefore, for simplicity, the function $y=x$ is adopted for the dimensional expansion \cite{han2025fagc}. 
 If $\vec{f}=(f_1,f_2...,f_{p})$ represents a $p$-dimensional feature vector in $\boldsymbol{F}$, its corresponding dimension-up feature vector is 
$\vec{f}^{*}=\{(f_1,f_1), (f_2,f_2),...,(f_{p},f_{p})\}$. 
Then, by applying Formula (\ref{eq1}) and Formula (\ref{eq2}), $\vec{f}^{*}$ is projected into the pre-shape space to obtain the corresponding pre-shape $\tau$. Similarly, the entire $\boldsymbol{F}$ can be projected into the pre-shape space as pre-shapes $\boldsymbol{\tau} =\{\textit{$\tau_1$},...,\textit{$\tau_N$} \}$. $\boldsymbol{\tau}$ is used for the next Geodesic surface construction.

\subsection{Construction of the Divergent Geodesic Surface}
The construction of divergent Geodesic surfaces is based on the iterative framework and is further optimized for application in small-sample deep learning scenarios. Conventional Geodesic curve interpolation is restricted to the original interpolation segments, which may cause the generated feature vectors to deviate from the true feature distribution when only a few training samples are available. Unlike the application in Ref. \cite{HAN2026112293}, the divergent Geodesic surface controllably extends outward beyond the boundaries of the initial data, enabling the augmented data on the surface to encapsulate richer geometric transformation information.

To independently control the perturbation magnitude while preserving the base interpolation scheme, a resulting interpolation weight vector $\bm{\vec{w}}$ is defined as follows:
\begin{equation}
\bm{\vec{w}}=
\left\{(w_1,\ldots,w_N)\mid
w_n=\beta_n\cdot\gamma_n,\ n\in[1,N]\right\}.
\end{equation}
$\bm{\vec{\beta}}$ represents a base interpolation weights, specifies the interpolation proportions along the Geodesic curves. Following Ref. \cite{paskin2022kendall}, the Dirichlet distribution is adopted to sample the base weights jointly, as each draw directly yields nonnegative proportions that sum to one and can be used to compute the interpolation ratio at each Geodesic step. Given the base weights $\bm{\vec{\alpha}}=(\alpha_1,\ldots,\alpha_N)$ sampled from the Dirichlet distribution, $\bm{\vec{\beta}}$ can be computed as:
\begin{equation}
\bm{\vec{\beta}}=
\left\{(\beta_1,\ldots,\beta_N)\mid
\beta_n=\frac{\alpha_n}{\sum_{j=1}^{n}\alpha_j},
\ n\in[1,N]\right\}.
\end{equation}
The divergence factor $\bm{\vec{\gamma}}$ is constructed from noise samples $\{z_1,\ldots,z_N\}$ drawn independently from the truncated standard normal distribution $\mathcal{N}_T(0,1,[-1,1])$ and a scale parameter $\sigma$ controlling the perturbation range, defined as:
\begin{equation}
\bm{\vec{\gamma}}=
\left\{(\gamma_1,\ldots,\gamma_N)\mid
\gamma_n=1+\sigma\cdot z_n,\ n\in[1,N]\right\}.
\end{equation}
where \(\sigma \geq 0\) is used to control the perturbation magnitude and thereby influence the spatial spread of samples on the constructed surface. With the unit offset, the original interpolation weights are recovered when \(\sigma=0\). The standard normal noise is truncated to the symmetric interval \([-1,1]\) so that upward and downward perturbations are equally likely. With this unit bound, the relative change in each base weight is bounded in magnitude by \(\sigma\), and the divergence factor \(\gamma_n\) is confined to \([1-\sigma,1+\sigma]\).

Then, the interpolation $\mu^*_n$ located on the divergent Geodesic surface can be computed as:
\begin{equation}\label{eq12}
\begin{aligned}
\mu^*_n & = \{\textit{C}_{(\mu^*_{n-1},\tau_{n})}(w_n)\,|\, n \in [2,N]\},
\end{aligned}
\end{equation}
where $\mu^*_1=\tau_{1}$ and $C(\cdot)$ represents the Geodesic curve. The divergent Geodesic surface $S_{DT}(\boldsymbol{\tau},\bm{\vec{w}})$ can be defined as:
\begin{equation}\label{eq13}
S_{DT}(\boldsymbol{\tau}, \bm{\vec{w}}) = \mu^*_N.
\end{equation}

\begin{figure}[!htbp]
\centering 
\includegraphics[width=9cm,height=.74\textheight,keepaspectratio]{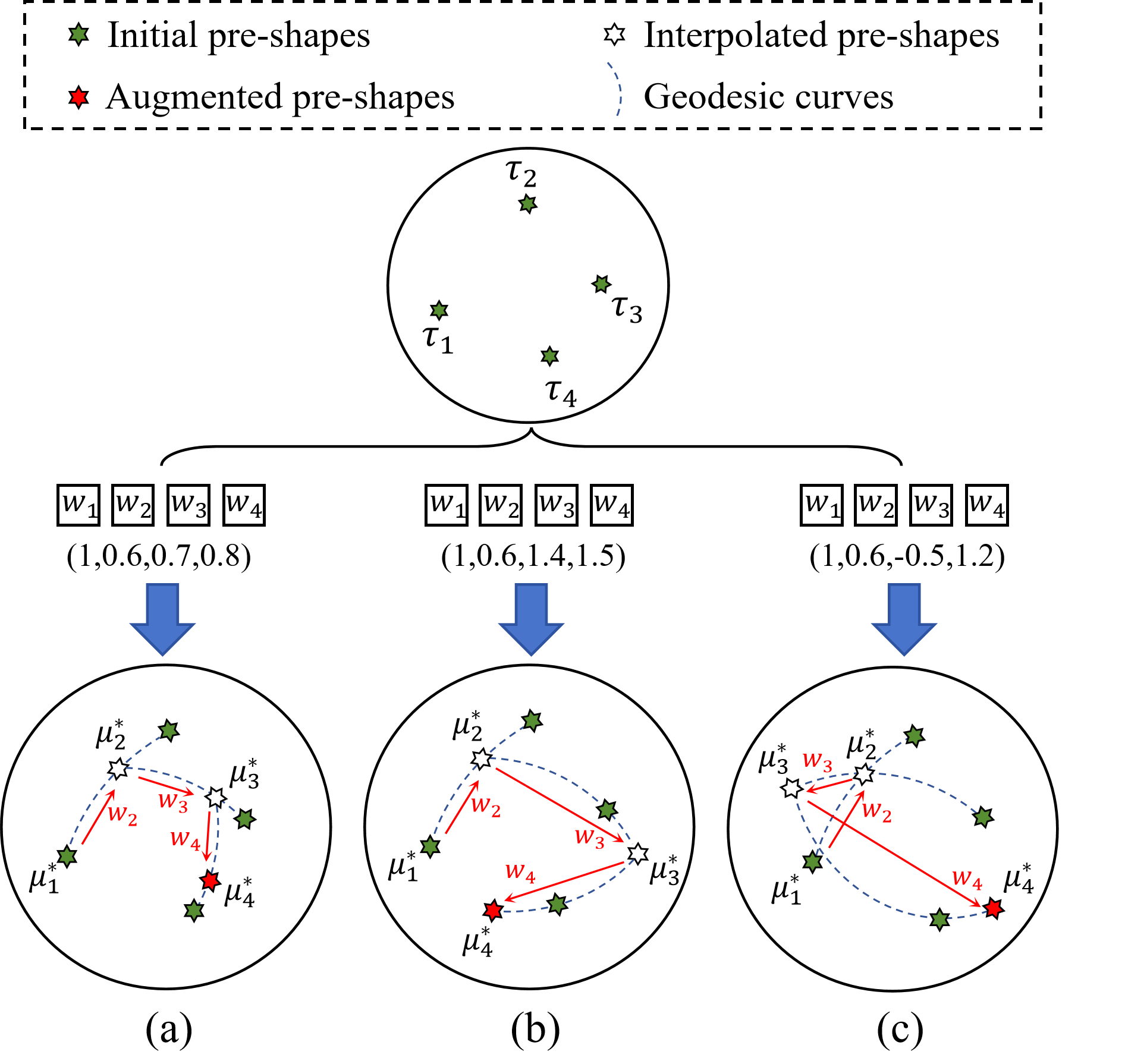}
\caption{The augmentation process of feature vectors under three representative weights. (a), (b), and (c) represent three cases in which the interpolation weights fall within the base range (0--1), exceed 1, and below 0, respectively.}
\label{fig3}
\end{figure}

Thus, the augmented feature vectors $\{ S_{DT}(\bm{\tau},\bm{\vec{w}}_1),..., S_{DT}(\bm{\tau},\bm{\vec{w}}_T) \}$ composed of $T$ samples can be obtained. 
The base interpolation weights \(\bm{\vec{\beta}}\) are perturbed by the divergence factor \(\bm{\vec{\gamma}}\), yielding the weight \(w_n \in [\beta_n(1-\sigma),\,\beta_n(1+\sigma)]\) that may fall outside \([0,1]\). For the Geodesic curve from the starting point $\mu^*_{n-1}$ to the endpoint $\tau_n$, $w_n>1$ continues the traversal past $\tau_n$, whereas $w_n<0$ extends it backward from $\mu^*_{n-1}$. Increasing $\sigma$ therefore permits larger deviations from the base interpolation weights, providing explicit control over the perturbation magnitude. 
Figure~\ref{fig3} illustrates three typical augmentation processes under different perturbations of $\bm{\vec{\gamma}}$. Specifically, (a) represents interpolation within the original range, while (b) and (c) represent extrapolation beyond the endpoint and starting point of the Geodesic curve, respectively.

To further enhance diversity and fully exploit the latent transformation information, we construct a comprehensive candidate set by aggregating multiple augmented feature vector groups. Specifically, the Dirichlet sampling process is repeated $L$ times to generate the weight set $\{\bm{\vec{\alpha}}^{1}_1,...,\bm{\vec{\alpha}}^{1}_T,...,\bm{\vec{\alpha}}^{L}_1,...,\bm{\vec{\alpha}}^{L}_T\}$. The candidate set marked as $\mathcal{S}_{L}$ is defined as:
\begin{equation}
\begin{aligned}
\mathcal{S}_{L} &= \{ \{\bm{\vec{s}}^{1}_1,...,\bm{\vec{s}}^{1}_T,...,\bm{\vec{s}}^{L}_1,...,\bm{\vec{s}}^{L}_T\} |\\
&\quad \bm{\vec{s}}^l_t = S_{DT}(\boldsymbol{\tau}, \bm{\vec{w}}^{l}_t), l \in [1,L], t \in [1,T] \},
\end{aligned}
\end{equation}
where $\bm{\vec{s}}^l_t$ denotes the $t$-th augmented sample within the $l$-th augmented group. The candidate set, comprising $L \times T$ vectors, provides an extensive coverage of the Geodesic surface in the pre-shape space. However, such a dense sampling inevitably introduces low-confidence samples and data redundancy, which may degrade the robustness of the learned model. To address these challenges, a dual feature selection mechanism is designed to systematically filter out anomalies and extract a high-quality, representative subset from $\mathcal{S}_{L}$ for downstream tasks.

\subsection{Dual Feature Selection Mechanism} \label{sec3.3}
\subsubsection{Distance-based Outlier Pruning}\label{sec3.3.1}
To ensure the robustness of the model and mitigate the influence of anomalous samples, a distance-based outlier removal procedure is implemented. 
For each augmented feature vector $\bm{\vec{s}}^l_t$ in the candidate set, its outlier score $G(\bm{\vec{s}^l_t})$ is defined as the mean geodesic distance to all other vectors in the same group.
\begin{equation}\label{eq14}
	G(\bm{\vec{s}^l_t})=\frac{1}{T-1}\sum_{t^{'}=1,t^{'} \neq t}^{T}d(\bm{\vec{s}}^l_t, \bm{\vec{s}}^l_{t^{'}}), t \in 1,2,...T,
\end{equation}
where $d(\cdot)$ is the Geodesic distance. A high value of $G(\bm{\vec{s}^l_t})$ indicates that the sample $\bm{\vec{s}^l_t}$ is spatially distant from the majority of the distribution.

Next, high-confidence samples are identified as those with the smallest outlier scores among the augmented feature vectors. For each group in $\mathcal{S}_{L}$, the candidate vectors $\{ \bm{\vec{s}}^l_1, \dots, \bm{\vec{s}}^l_T \}$ are sorted in the ascending order of their outlier scores. 
Then, the proportion of samples retained in each group is controlled by a predefined hyperparameter
$q \in (0,1]$, resulting in $\mathcal{Q} = \lfloor q \cdot T \rfloor$ preserved samples per group, where $\lfloor \cdot \rfloor$ denotes the floor function.
A filtering threshold $\phi^l$ is accordingly defined as the $\mathcal{Q}$-th smallest outlier score among $\{ G(\bm{\vec{s}}^l_1), \dots, G(\bm{\vec{s}}^l_T) \}$. The resulting high-confidence subset for the $l$-th group, denoted $\mathcal{H}^l$, is formally given by:
\begin{equation}\label{eq15}
\mathcal{H}^l = \{ \bm{\vec{s}}^l_t \mid G(\bm{\vec{s}}^l_t) \leq \phi^l, t \in [1,T] \}.
\end{equation}
The final robust candidate set $\mathcal{H}_{rb}$ is then constructed by aggregating the filtered subsets across all $L$ groups as:
\begin{equation}\label{eq16}
\mathcal{H}_{rb} = \bigcup_{l=1}^{L} \mathcal{H}^l.
\end{equation}

\subsubsection{Diversity-guided Representative Selection}
To further refine the filtered high-confidence set $\mathcal{H}_{rb}$ and enhance the diversity of the augmented feature vectors, a diversity-guided representative selection procedure is performed. The objective is to construct a subset $\mathcal{R}\subset \mathcal{H}_{rb}$ of preset size $K$ that provides broad coverage of the retained feature distribution while reducing redundancy.

A diversity-guided strategy is employed based on the maximum cumulative Geodesic distance criterion. Firstly, the candidate with the highest outlier score in the filtered set is selected to provide a spatially distinct starting point. Subsequently, representative feature vectors are iteratively selected by maximizing their cumulative Geodesic distances to the previously selected vectors. The selection process is formulated as:
\begin{equation}
\bm{\vec{r}}_k =
\begin{cases}
\displaystyle
\underset{\bm{\vec{s}}\in \mathcal{H}_{rb}}{\arg\max}
G(\bm{\vec{s}}),
& k=1, \\[10pt]
\displaystyle
\underset{\bm{\vec{s}}\in \mathcal{H}_{rb}\setminus \mathcal{R}_{k-1}}{\arg\max}
\sum_{j=1}^{k-1}d(\bm{\vec{s}},\bm{\vec{r}}_j),
& 2\leq k\leq K.
\end{cases}
\label{eq:representative_selection}
\end{equation}
where $\mathcal{R}_{k-1}=\{\boldsymbol{\vec{r}}_1,\ldots,\boldsymbol{\vec{r}}_{k-1}\}$ denotes the set of previously selected feature vectors, and $K$ is the preset number of representative features. The process continues until $K$ feature vectors have been selected, yielding the final representative subset $\mathcal{R}$.
By iteratively selecting the candidate with the largest cumulative Geodesic distance to the previously selected feature vectors, the resulting subset $\mathcal{R}$ favors spatially dispersed and representative features in the pre-shape space. 

\FloatBarrier
\section{Experiments}
\subsection{Experimental Settings}
\subsubsection{Datasets} \label{sec:datasets}
The information-rich ImageNet-1K dataset \cite{russakovsky2015imagenet} is selected for pre-training deep models to obtain high-quality feature extractors. As one of the most widely used image classification benchmarks in computer vision, the ImageNet-1K dataset has become a preferred data source for deep model pre-training due to its sufficient sample size and broad category coverage. Through adequate pre-training on ImageNet-1K, models can learn general visual representations with strong generalization ability, thereby building high-performance feature extractors to serve various downstream vision tasks.
The datasets used for downstream tasks include CIFAR100 \cite{2009Learning}, CUB$\_$200$\_$2011 \cite{WahCUB_200_2011}, Animals-90 \cite{banerjee2021animals}, and Oxford-IIIT Pets \cite{parkhi2012cats}. Covering different domains with moderate size and strong diversity, these datasets can verify the generalization ability of the pre-trained features.
The details of various datasets are as follows:

\begin{itemize}
	\item \textbf{ImageNet-1k} consists of approximately 1.28 million color images with variable resolutions, typically processed at 224×224 pixels. These data are organized into 1,000 object categories, with an average of 1,300 images per category.
	
    \item \textbf{CIFAR-100} (CIFAR) consists of 60,000 color images with the resolution of 32×32 pixels. These data are divided into 100 uniformly distributed categories, with 600 images per category.

    \item \textbf{CUB-200-2011} (CUB) contains 11,788 color images with the resolution of 224×224 pixels. These data are distributed across 200 bird species categories, with approximately 60 images per category.

    \item \textbf{Animals-90} (Animals) comprises 5,400 color images 
    distributed across 90 animal categories, with 60 images 
    per category.

    \item \textbf{Oxford-IIIT Pets} (Pets) includes 7,349 color images typically formatted at 224×224 pixels. These data encompass 37 pet breed categories, with an average of 200 images per category.
\end{itemize}

\subsubsection{Training Details}
When employing the FADGS-PSS to enhance deep learning and machine learning performance in small-sample scenarios, the model first undergoes standard training to reach its optimal baseline on the available data. Subsequently, specific layers (typically the terminal layers) are designated for fine-tuning, while the preceding layers are frozen to function as a fixed feature extractor. The extracted features are then augmented by the FADGS-PSS, and the terminal layers are fine-tuned using these augmented vectors to further boost performance. Since features extracted by high-level layers exhibit greater discriminative power compared to low-level ones, the final classification layer is selected for intensive training in the experiments. Consequently, the FADGS-PSS is theoretically compatible with a wide range of deep learning architectures.
A pre-trained ResNet101 network without the output layer is employed as the feature extractor for data feature extraction. The extracted discriminative feature vectors are classified using standard machine learning classifiers from the PyTorch scikit-learn library, with all hyperparameters kept at their default settings. Notably, when training the MLP, AdamW \cite{loshchilov2017decoupled} is used as the optimizer, with the learning rate set to 0.001. 

In the FADGS-PSS, the perturbation scale $\sigma$ is set to 8, with its influence on the augmentation process examined in Section \ref{sec4.5}. For each category with $N$ initial samples, $L=10$ candidate groups are generated, each containing $T=10N$ augmented feature vectors. For distance-based outlier pruning, the retention ratio $q$ is set to 0.5, meaning that 50\% of the candidate feature vectors with the lowest outlier scores are retained in each group. Subsequently, diversity-guided representative selection is performed to obtain $K=10N$ augmented feature vectors in $\mathcal{R}$. Other parameter settings are specified in the corresponding experiments.
It is worth noting that feature augmentation is performed within individual categories. The category-wise strategy assumes that deep feature extractors can distinguish features across categories. All experimental results are reported as the mean ± standard deviation over three independent runs.

\subsection{Quality Assessment of the FADGS-PSS}
In this section, four subsets are constructed from the 100 categories of the CUB dataset by sampling 5, 10, 20, and 30 samples per category.  
Ten different pre-trained deep learning model architectures are employed as feature extractors to validate the performance of the FADGS-PSS across various deep learning scenarios. The selected architectures include foundational ResNet series \cite{2016deep}, VGG \cite{2014very}, modern designs like MobileNet \cite{2017mobilenets} and DenseNet \cite{2016densely}, as well as the latest Transformer series \cite{2020An}. The augmented feature vectors and initial feature vectors are input into the MLP for classification.
The experimental results are shown in Table \ref{tab4}. The FADGS-PSS improves the performance of all deep model architectures in small-sample scenarios by approximately 4$\%$. Overall, the magnitude of performance improvement decreases as the baseline performance increases. Specifically, the improvement is more significant, reaching about 9$\%$, in the 5-shot setting with ResNet18, while it is less pronounced in the 30-shot setting with Swin Transformer due to the higher baseline. The trend indicates that the FADGS-PSS is more suitable for extreme small-sample tasks and has limited effectiveness in scenarios with sufficient supervision.
The essence of constructing the Geodesic surfaces in the pre-shape space lies in filling topological vacancies within latent feature distributions through manifold interpolation. However, when original samples sufficiently cover the Geodesic neighborhoods of the manifold, the addition of Geodesic surface samples induces increased redundancy in the feature space.

Next, in order to validate the performance of the FADGS-PSS on machine learning methods, the feature extractor is fixed as ResNet101 to extract feature vectors from the CUB dataset, which are then fed into five common classifiers. The selected machine learning classifiers include MLP \cite{rumelhart1986learning}, SVC \cite{cortes1995support}, K-NN \cite{cover1967nearest}, Random Forest \cite{breiman2001random}, and Naive Bayes \cite{domingos1997optimality}.
The experimental results are shown in Table \ref{tab1}. The feature vectors augmented by the FADGS-PSS significantly improved the performance of the classifiers for downstream tasks. Overall, in small-sample scenarios, the addition of the FADGS-PSS boosted the classifier performance by approximately 17$\%$. Specifically, the performance improvement is greatest under the Naive Bayes classifier, with an average increase of about 47$\%$ across all scenarios. The best classification performance is achieved when using MLP to classify the augmented feature vectors, demonstrating the application potential of the FADGS-PSS in the field of deep learning. Furthermore, the results in Table \ref{tab1} further confirm that the advantages of the FADGS-PSS in extremely small-sample scenarios also extend to the machine learning applications.

\begin{table}[!htbp]
\PRtable
\caption{The comparison of top-1 classification accuracy ($\%$) when applying the FADGS-PSS across different deep model architectures. ``$-$'' and ``$+$'' indicate the performance changes before and after incorporating the FADGS-PSS, respectively. $n$-shot represents $n$ samples per category.}
\label{tab4}
\setlength{\tabcolsep}{1.2pt}
\begin{tabular*}{\linewidth}{@{\extracolsep{\fill}}l*{8}{c}@{}}
\toprule
\multirow{2}{*}{Methods} & \multicolumn{2}{c}{5-shot} & \multicolumn{2}{c}{10-shot} & \multicolumn{2}{c}{20-shot} & \multicolumn{2}{c}{30-shot} \\
\cmidrule(lr){2-3}\cmidrule(lr){4-5}\cmidrule(lr){6-7}\cmidrule(lr){8-9}
 & $-$ & $+$ & $-$ & $+$ & $-$ & $+$ & $-$ & $+$ \\
\midrule
ResNet18 \cite{2016deep} & 46.58 & \textbf{50.98} & 55.45 & \textbf{59.15} & 63.34 & \textbf{64.80} & 64.49 & \textbf{66.45} \\[-7pt]
 & $\pm$0.37 & $\pm$0.18 & $\pm$0.44 & $\pm$0.49 & $\pm$0.13 & $\pm$0.46 & $\pm$0.32 & $\pm$0.41 \\
ResNet50 \cite{2016deep} & 53.07 & \textbf{56.77} & 64.01 & \textbf{64.25} & 67.60 & \textbf{70.25} & 68.89 & \textbf{71.61} \\[-7pt]
 & $\pm$0.19 & $\pm$0.21 & $\pm$0.42 & $\pm$0.26 & $\pm$0.28 & $\pm$0.45 & $\pm$0.24 & $\pm$0.47 \\
ResNet101 \cite{2016deep} & 53.25 & \textbf{57.89} & 60.65 & \textbf{65.29} & 66.69 & \textbf{71.16} & 70.16 & \textbf{72.21} \\[-7pt]
 & $\pm$0.35 & $\pm$0.38 & $\pm$0.21 & $\pm$0.43 & $\pm$0.30 & $\pm$0.29 & $\pm$0.46 & $\pm$0.33 \\
ResNetXt50 \cite{2016aggregated} & 54.16 & \textbf{57.63} & 61.42 & \textbf{64.56} & 68.26 & \textbf{69.97} & 70.22 & \textbf{72.63} \\[-7pt]
 & $\pm$0.45 & $\pm$0.22 & $\pm$0.36 & $\pm$0.48 & $\pm$0.17 & $\pm$0.49 & $\pm$0.39 & $\pm$0.25 \\
WRN50\_2 \cite{2016wide} & 55.62 & \textbf{57.45} & 62.15 & \textbf{63.76} & 67.53 & \textbf{69.10} & 70.01 & \textbf{71.23} \\[-7pt]
 & $\pm$0.30 & $\pm$0.34 & $\pm$0.43 & $\pm$0.20 & $\pm$0.37 & $\pm$0.34 & $\pm$0.46 & $\pm$0.38 \\
VGG16 \cite{2014very} & 50.52 & \textbf{54.66} & 57.65 & \textbf{61.73} & 64.94 & \textbf{67.56} & 68.05 & \textbf{68.82} \\[-7pt]
 & $\pm$0.50 & $\pm$0.24 & $\pm$0.46 & $\pm$0.32 & $\pm$0.11 & $\pm$0.49 & $\pm$0.40 & $\pm$0.28 \\
MobileNet \cite{2017mobilenets} & 49.41 & \textbf{54.44} & 57.02 & \textbf{61.63} & 65.15 & \textbf{68.30} & 65.92 & \textbf{70.11} \\[-7pt]
 & $\pm$0.36 & $\pm$0.38 & $\pm$0.29 & $\pm$0.45 & $\pm$0.32 & $\pm$0.23 & $\pm$0.41 & $\pm$0.35 \\
DenseNet121 \cite{2016densely} & 56.11 & \textbf{58.12} & 63.48 & \textbf{66.09} & 70.36 & \textbf{71.60} & 72.49 & \textbf{73.57} \\[-7pt]
 & $\pm$0.47 & $\pm$0.26 & $\pm$0.37 & $\pm$0.44 & $\pm$0.22 & $\pm$0.43 & $\pm$0.22 & $\pm$0.49 \\
Swin\_Transformer \cite{liu2021swin} & 62.95 & \textbf{64.55} & 68.89 & \textbf{71.22} & 75.77 & \textbf{77.55} & 78.53 & \textbf{79.61} \\[-7pt]
 & $\pm$0.25 & $\pm$0.32 & $\pm$0.48 & $\pm$0.30 & $\pm$0.36 & $\pm$0.27 & $\pm$0.36 & $\pm$0.50 \\
ViT\_Max \cite{tu2022maxvit} & 58.21 & \textbf{59.66} & 65.89 & \textbf{67.82} & 72.10 & \textbf{74.23} & 74.86 & \textbf{77.30} \\[-7pt]
 & $\pm$0.21 & $\pm$0.35 & $\pm$0.20 & $\pm$0.46 & $\pm$0.23 & $\pm$0.50 & $\pm$0.28 & $\pm$0.44 \\
\midrule
Average & 53.99 & \textbf{57.22} & 61.66 & \textbf{64.55} & 68.17 & \textbf{70.45} & 70.36 & \textbf{72.35} \\[-7pt]
 & $\pm$0.34 & $\pm$0.28 & $\pm$0.37 & $\pm$0.38 & $\pm$0.25 & $\pm$0.40 & $\pm$0.35 & $\pm$0.39 \\
\bottomrule
\end{tabular*}
\end{table}

\begin{table}[!htbp]
\PRtable
\caption{The comparison of top-1 classification accuracy ($\%$) when applying the FADGS-PSS across different classifiers. ``$-$'' and ``$+$'' indicate the performance changes before and after incorporating the FADGS-PSS, respectively. $n$-shot represents $n$ samples per category.}
\label{tab1}
\setlength{\tabcolsep}{1.2pt}
\begin{tabular*}{\linewidth}{@{\extracolsep{\fill}}l*{8}{c}@{}}
\toprule
\multirow{2}{*}{Methods} & \multicolumn{2}{c}{5-shot} & \multicolumn{2}{c}{10-shot} & \multicolumn{2}{c}{20-shot} & \multicolumn{2}{c}{30-shot} \\
\cmidrule(lr){2-3}\cmidrule(lr){4-5}\cmidrule(lr){6-7}\cmidrule(lr){8-9}
 & $-$ & $+$ & $-$ & $+$ & $-$ & $+$ & $-$ & $+$ \\
\midrule
MLP & 44.78 & \textbf{50.60} & 55.90 & \textbf{58.61} & 62.76 & \textbf{65.50} & 65.70 & \textbf{66.98} \\[-7pt]
 & $\pm$0.24 & $\pm$0.39 & $\pm$0.17 & $\pm$0.40 & $\pm$0.36 & $\pm$0.23 & $\pm$0.48 & $\pm$0.41 \\
SVC & 37.87 & \textbf{45.63} & 48.92 & \textbf{54.82} & 58.67 & \textbf{63.24} & 62.53 & \textbf{65.44} \\[-7pt]
 & $\pm$0.31 & $\pm$0.16 & $\pm$0.40 & $\pm$0.33 & $\pm$0.23 & $\pm$0.47 & $\pm$0.37 & $\pm$0.35 \\
K-NN & 26.81 & \textbf{43.31} & 34.18 & \textbf{46.86} & 40.76 & \textbf{47.07} & 43.88 & \textbf{48.21} \\[-7pt]
 & $\pm$0.19 & $\pm$0.34 & $\pm$0.38 & $\pm$0.24 & $\pm$0.28 & $\pm$0.50 & $\pm$0.22 & $\pm$0.23 \\
Random Forest & 32.99 & \textbf{42.74} & 43.99 & \textbf{49.89} & 50.17 & \textbf{53.12} & 53.12 & \textbf{56.20} \\[-7pt]
 & $\pm$0.37 & $\pm$0.25 & $\pm$0.17 & $\pm$0.46 & $\pm$0.30 & $\pm$0.25 & $\pm$0.49 & $\pm$0.22 \\
Naive Bayes & 6.92 & \textbf{30.44} & 26.02 & \textbf{44.39} & 42.40 & \textbf{52.12} & 47.51 & \textbf{53.23} \\[-7pt]
 & $\pm$0.33 & $\pm$0.40 & $\pm$0.20 & $\pm$0.41 & $\pm$0.44 & $\pm$0.20 & $\pm$0.34 & $\pm$0.36 \\
\midrule
Average & 29.87 & \textbf{42.54} & 41.80 & \textbf{50.91} & 50.95 & \textbf{56.21} & 54.55 & \textbf{58.01} \\[-7pt]
 & $\pm$0.29 & $\pm$0.31 & $\pm$0.26 & $\pm$0.37 & $\pm$0.32 & $\pm$0.33 & $\pm$0.38 & $\pm$0.31 \\
\bottomrule
\end{tabular*}
\end{table}

\FloatBarrier
\subsection{Comparison with Feature Augmentation Methods}

\begin{table}[!htbp]
\PRtable
\caption{The top-1 classification accuracy ($\%$) of the FADGS-PSS compared to other feature augmentation methods across different datasets.}
\label{tab2}
\begin{tabular*}{\linewidth}{@{\extracolsep{\fill}}l*{4}{c}@{}}
\toprule
Methods & CIFAR & CUB & Animals & Pets \\
\midrule
Baseline & 50.30\,$\pm$\,0.21 & 72.64\,$\pm$\,0.33 & 90.80\,$\pm$\,0.12 & 90.60\,$\pm$\,0.22 \\
Mani-Mix-up \cite{verma2019manifold} & 52.10\,$\pm$\,0.39 & 72.82\,$\pm$\,0.35 & 90.90\,$\pm$\,0.15 & 91.00\,$\pm$\,0.27 \\
SFA-S \cite{li2021simple} & 53.60\,$\pm$\,0.33 & 75.12\,$\pm$\,0.28 & 90.40\,$\pm$\,0.41 & 90.90\,$\pm$\,0.14 \\
MoEx \cite{li2021feature} & 51.80\,$\pm$\,0.24 & 73.63\,$\pm$\,0.18 & 90.00\,$\pm$\,0.17 & 90.20\,$\pm$\,0.21 \\
FL-SMOTE \cite{liu2024feature} & 52.00\,$\pm$\,0.35 & 74.52\,$\pm$\,0.21 & 90.80\,$\pm$\,0.32 & 91.00\,$\pm$\,0.17 \\
FAGC \cite{han2025fagc} & 54.10\,$\pm$\,0.41 & 73.13\,$\pm$\,0.26 & 91.50\,$\pm$\,0.09 & 91.20\,$\pm$\,0.23 \\
FLOWER-BG \cite{ma2024few} & 49.00\,$\pm$\,0.28 & 68.67\,$\pm$\,0.31 & 91.60\,$\pm$\,0.12 & 90.30\,$\pm$\,0.08 \\
FroFA-B \cite{bar2024frozen} & 50.10\,$\pm$\,0.34 & 72.14\,$\pm$\,0.19 & 90.40\,$\pm$\,0.10 & 90.90\,$\pm$\,0.16 \\
CPA-inspired \cite{wang2025class} & 51.60\,$\pm$\,0.30 & 76.62\,$\pm$\,0.18 & 91.50\,$\pm$\,0.13 & 91.00\,$\pm$\,0.12 \\
FADGS-PSS (Ours) & \textbf{55.20\,$\pm$\,0.23} & \textbf{80.60\,$\pm$\,0.28} & \textbf{92.10\,$\pm$\,0.31} & \textbf{91.50\,$\pm$\,0.11} \\
\bottomrule
\end{tabular*}
\end{table}

The FADGS-PSS is compared with eight feature augmentation methods 
on four datasets: CIFAR \cite{2009Learning}, 
CUB \cite{WahCUB_200_2011}, 
Animals \cite{banerjee2021animals}, and 
Pets \cite{parkhi2012cats}. 
The comparative methods include Mani-Mix-up \cite{verma2019manifold}, 
SFA-S \cite{li2021simple}, MoEx \cite{li2021feature}, 
FL-SMOTE \cite{liu2024feature}, FAGC \cite{han2025fagc}, 
FLOWER-BG \cite{ma2024few}, FroFA-B \cite{bar2024frozen}, 
and CPA-inspired augmentation \cite{wang2025class}. 
The latter three are adapted for offline augmentation via 
ball-based sampling, channel-wise brightness perturbation, 
and class-specific Gaussian sampling, respectively.
These datasets encompass diverse data categories, scenarios, 
and resolutions to maximally simulate real-world application 
conditions. The experimental data are prepared using a 
small-sample setup, extracting 20 categories from each dataset 
with 4 samples per category. The augmentation process for all 
methods is performed within each category, generating 100 
additional feature vectors per category. The augmented and 
initial feature vectors are input into the MLP for classification.

Results in Table \ref{tab2} reveal that the FADGS-PSS achieves 
the best classification performance across all four datasets, 
outperforming the strongest competing methods by 1.10, 3.98, 
0.50, and 0.30 percentage points, respectively. The FADGS-PSS 
shows relative accuracy improvements of approximately 10$\%$ 
over the baseline on datasets with relatively low baseline 
accuracy, such as CIFAR and CUB. When the baseline accuracy 
of the model is already high, e.g., on the Animals and Pets 
datasets, the performance gain from incorporating the FADGS-PSS 
diminishes. These results demonstrate the effectiveness of the 
FADGS-PSS in the evaluated small-sample learning tasks. 
It is also observed that the FADGS-PSS consistently outperforms 
the FAGC across all four datasets. Compared with Geodesic curves, 
Geodesic surfaces allow more than two pre-shapes to contribute 
to each generated feature vector, providing greater flexibility 
for feature augmentation.

\subsection{Visualization of the Augmented Feature Vectors}
\begin{figure}[!htbp]
	\centering 
	\includegraphics[width=\linewidth,height=.74\textheight,keepaspectratio]{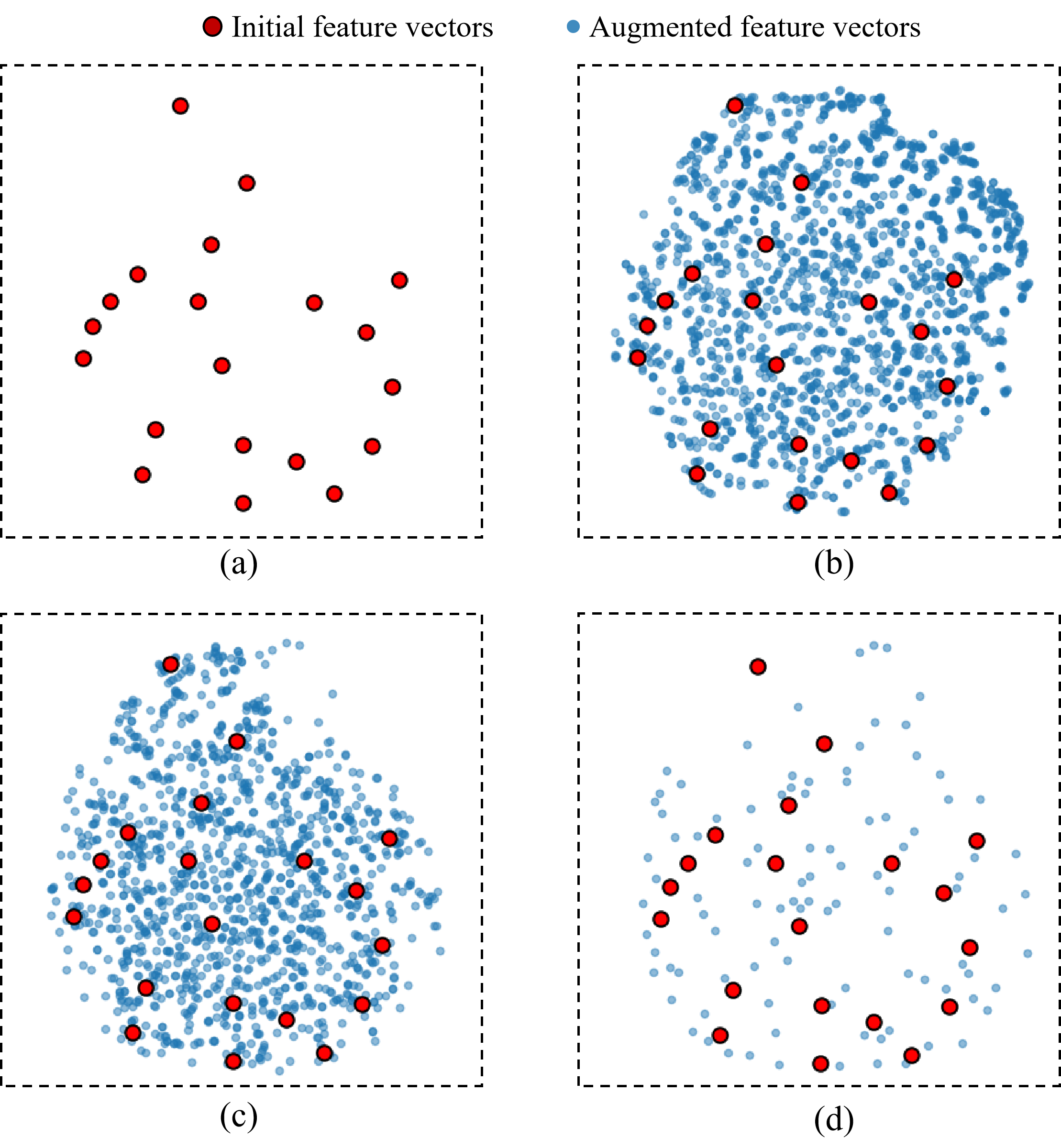}
	\caption{The visualizations of the feature augmentation process using the FADGS-PSS. (a) Initial feature vectors; (b) a collection of $L$ augmented vector groups on the divergent Geodesic surfaces; (c) the high-confidence feature vectors obtained after outlier pruning; (d) the final high-quality feature vectors obtained through diversity-guided representative selection.}
	\label{poc} 
\end{figure}

\begin{figure}[!htbp]
\centering 
\includegraphics[width=8cm,height=.74\textheight,keepaspectratio]{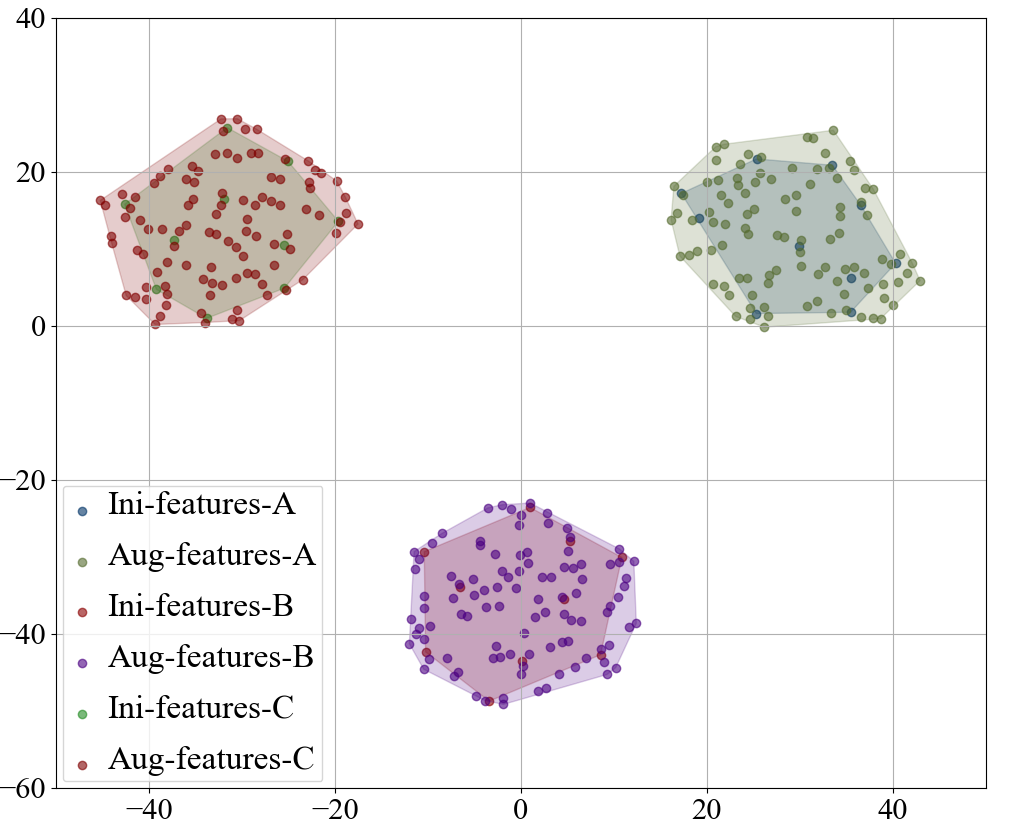}
\caption{The t-SNE visualizations of the initial and augmented feature vectors for categories A, B, and C in the CUB dataset. The number of initial feature vectors is 10, and the augmented feature vectors are 100.}
\label{fig4}
\end{figure}

\begin{figure}[!htbp]
\centering 
\includegraphics[width=7cm,height=.74\textheight,keepaspectratio]{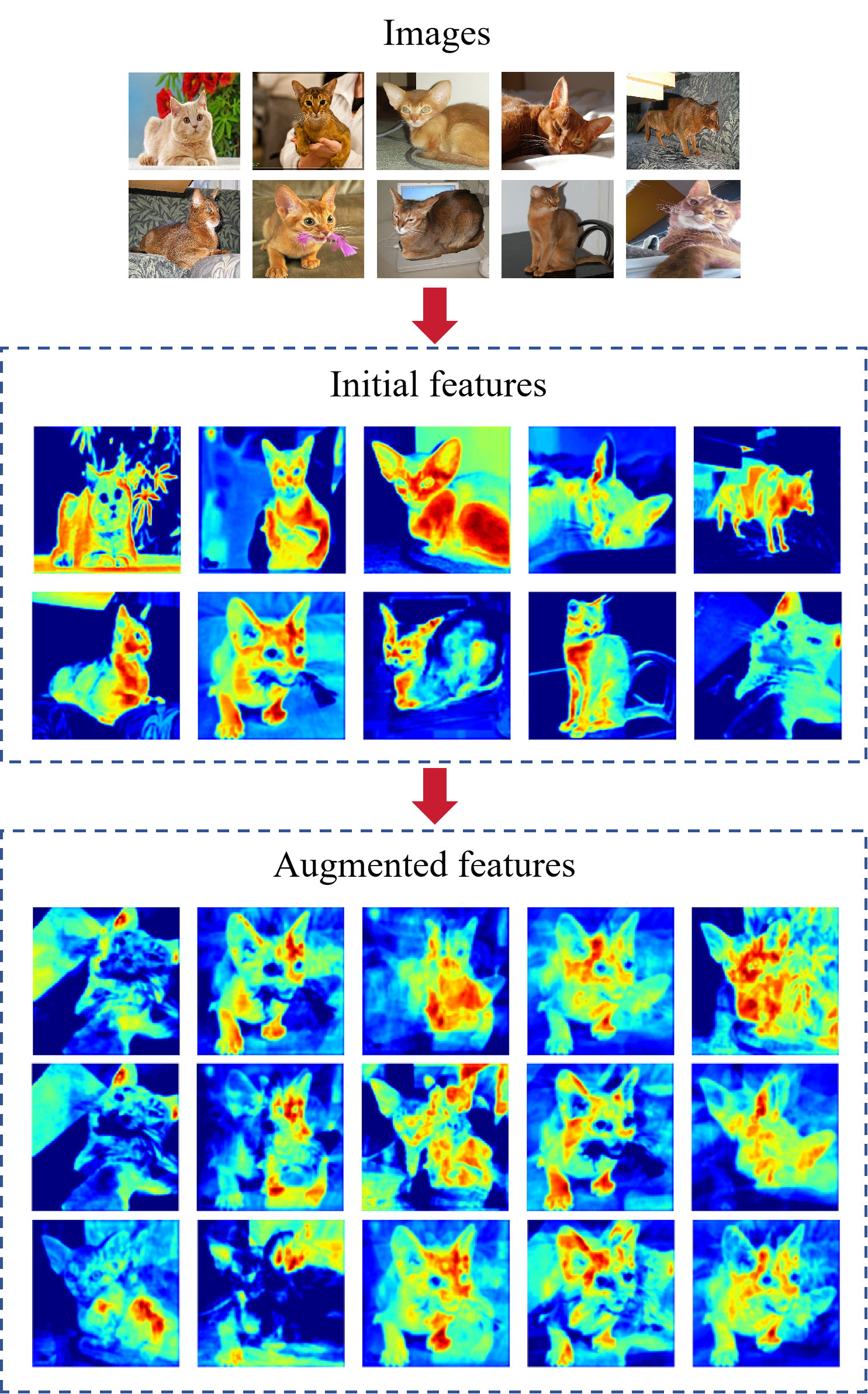}
\caption{The comparison of the initial feature vectors and augmented feature vectors in heat-maps.}
\label{fig5}
\end{figure}

To enhance the interpretability of data augmentation methods, t-SNE \cite{maaten2008visualizing} and heat-map techniques are employed to visualize the feature vectors augmented with the FADGS-PSS.
The initial feature vectors are extracted by ResNet101 from the CUB dataset \cite{WahCUB_200_2011} and projected into the pre-shape space.
In Figure \ref{poc}, the process from initial feature vectors to final augmented feature vectors in the FADGS-PSS is visually illustrated. 
As shown in Figure \ref{fig4}, the initial and augmented feature vectors of categories A, B, and C form three clearly separated clusters in the t-SNE embedding. The augmented feature vectors are distributed around the corresponding initial samples and cover broader regions within each category. Despite the increased feature diversity, no obvious overlap is observed among the three categories. These observations suggest that the FADGS-PSS expands the intra-class feature distributions while largely preserving inter-class separation in the visualized feature space.
Figure \ref{fig5} further illustrates the differences in feature responses before and after augmentation. The initial feature heatmaps exhibit prominent high-response regions around the cats' ears, faces, and bodies, with relatively low responses in most background areas. After augmentation, several characteristic response regions remain visible, particularly around the ears and facial features. Meanwhile, the intensity and spatial distribution of these responses vary among the augmented feature vectors, with some showing more concentrated facial responses and others exhibiting more diffuse activation patterns. These observations indicate that the FADGS-PSS introduces variations in feature responses while retaining recognizable object-related patterns in many augmented feature vectors.
Some activation patterns that are prominent in the initial features are less pronounced in the final augmented set. Since the visualized samples have undergone both feature generation and selection, the differences reflect the combined outcome of the augmentation process. The retained patterns and variations in their relative strengths provide a qualitative indication of how information from the limited initial samples is represented in the final training features.

\subsection{Influence of the perturbation scale \texorpdfstring{$\sigma$}{sigma}} \label{sec4.5}
\begin{figure}[!htbp]
\centering 
\includegraphics[width=11cm,height=.74\textheight,keepaspectratio]{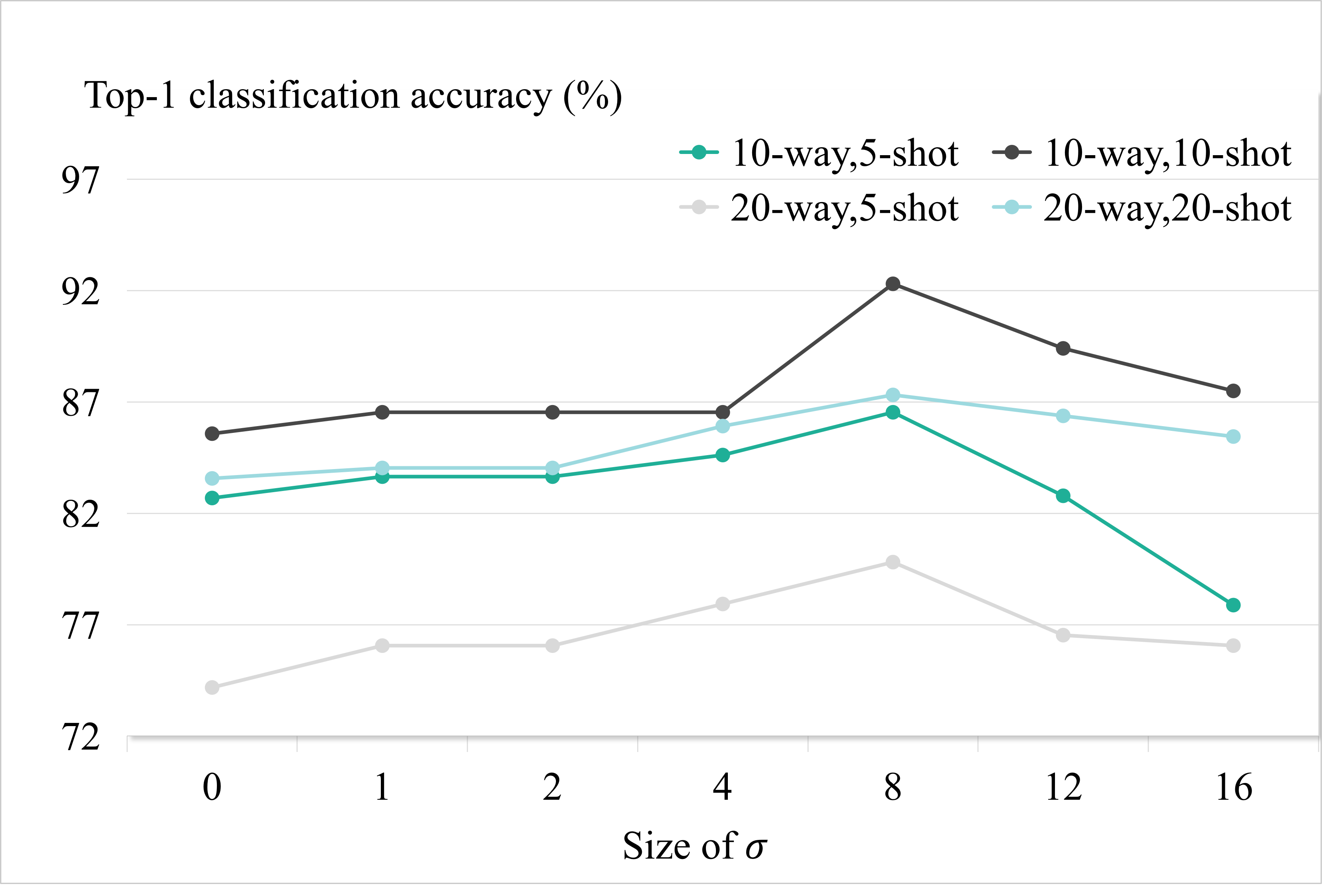}
\caption{Plot of model performance for $\sigma$ augmented using the FADGS-PSS.}
\label{fangcha}
\end{figure}
To examine the influence of the perturbation scale $\sigma$ on classification performance, experiments are conducted on the CUB dataset using an MLP classifier under four settings: 10-way 5-shot, 10-way 10-shot, 20-way 5-shot, and 20-way 20-shot. The values of $\sigma$ are set to ${0,1,2,4,8,12,16}$, while the other experimental parameters remain fixed.
The experimental results are presented in Figure \ref{fangcha}. Across all settings, classification accuracy generally improves as the perturbation scale increases, reaches a maximum at an intermediate value, and subsequently declines. Small perturbations produce relatively limited improvements, whereas moderate perturbations provide greater benefits. All settings attain their highest observed accuracy at the same candidate value, suggesting a consistent parameter choice within the evaluated configurations. Further increases in $\sigma$ reduce performance, with the magnitude of the decline varying across settings. In the most affected setting, strong perturbations even lead to lower accuracy than the unperturbed case.
The decline may result from excessive expansion of the augmentation range in pursuit of diversity, potentially reducing the confidence of the augmented feature vectors when the initial samples are scarce. The results therefore suggest that greater perturbation does not necessarily yield more effective augmentation. An appropriate value of $\sigma$ should balance additional feature variation with downstream classification performance, with the observed common peak providing empirical guidance for the evaluated settings.

\subsection{Proportion of the outlier pruning} \label{sec4.6}
\begin{figure}[!htbp]
\centering 
\includegraphics[width=11cm,height=.74\textheight,keepaspectratio]{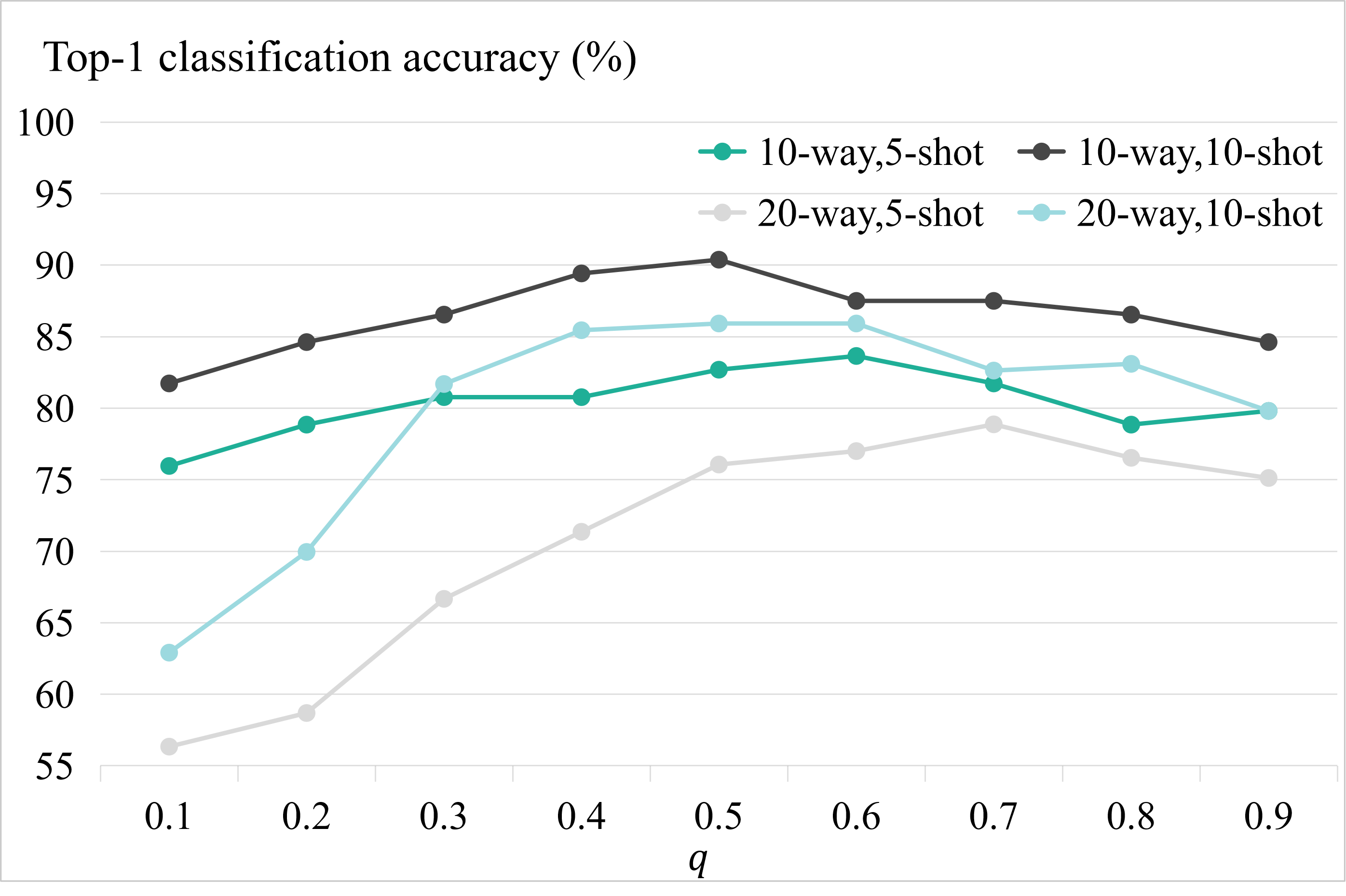}
\caption{Diagram of the model performance with $q$. The larger the value of $q$, the more feature vectors will be retained after outlier pruning.}
\label{fignoise}
\end{figure}
In the dual feature selection mechanism, the retention ratio $q$ controls the proportion of augmented feature vectors retained during outlier pruning. A smaller $q$ imposes stricter filtering, whereas a larger $q$ retains more candidates for subsequent diversity-guided representative selection. To investigate the influence of $q$ on classification performance, experiments are conducted on the CUB dataset using an MLP under four settings: 10-way 5-shot, 10-way 10-shot, 20-way 5-shot, and 20-way 10-shot. The value of $q$ ranges from 0.1 to 0.9 in increments of 0.1, with lower-scoring candidates retained according to the procedure described in Section \ref{sec3.3.1}.
As shown in Figure \ref{fignoise}, classification accuracy generally improves as $q$ increases, reaches a maximum at an intermediate value, and subsequently declines with some fluctuations. The best performance is obtained at $q=0.6$ and $q=0.5$ under the 10-way 5-shot and 10-way 10-shot settings, respectively. The 20-way 5-shot setting favors $q=0.7$, while the 20-way 10-shot setting achieves its highest accuracy at $q=0.6$. Despite differences across settings, the best-performing retention ratios consistently fall within the range of $0.5$–$0.7$.

\subsection{Incremental Component Analysis}

To investigate the contributions of different components of the FADGS-PSS, an incremental component analysis is conducted using a 20-class 4-shot subset sampled from the CUB dataset, with Random Forest as the classifier. Starting from direct classification of the extracted feature vectors, four components are progressively introduced: projection into the pre-shape space (Pro), conventional Geodesic surface construction (CT), the divergence factor $\bm{\vec{\gamma}}$, and the dual feature selection mechanism (DM). Each configuration retains all components introduced in the preceding configurations.

\begin{table}[!htbp]
\PRtable
\caption{Top-1 classification accuracy (\%) under different incremental component configurations. ``+'' and ``--'' indicate the inclusion and exclusion of a component, respectively.}
\label{tab3}
\setlength{\tabcolsep}{8pt}
\begin{tabular}{ccccc}
\toprule
Pro & CT & $\bm{\vec{\gamma}}$ & DM & Accuracy (\%) \\
\midrule
-- & -- & -- & -- & 64.32 $\pm$ 0.21 \\
+  & -- & -- & -- & 68.54 $\pm$ 0.35 \\
+  & +  & -- & -- & 62.44 $\pm$ 0.29 \\
+  & +  & +  & -- & 65.13 $\pm$ 0.41 \\
+  & +  & +  & +  & \textbf{73.24 $\pm$ 0.33} \\
\bottomrule
\end{tabular}
\end{table}

As shown in Table \ref{tab3}, projecting the extracted features into the pre-shape space improves classification accuracy from 64.32\% to 68.54\%. However, introducing conventional Geodesic surface construction reduces the accuracy to 62.44\%, suggesting that interpolation within the limited initial feature distribution does not necessarily improve classification performance. Incorporating the divergence factor increases the accuracy to 65.13\%, indicating that expanding the interpolation range partially alleviates this limitation. Finally, the addition of the dual feature selection mechanism further improves the accuracy to 73.24\%, achieving the best performance among all configurations. These results highlight the importance of combining divergent Geodesic surface construction with effective feature selection for small-sample learning.

\FloatBarrier
\section{Conclusion}
A feature augmentation method, termed FADGS-PSS, is proposed to improve the model performance in small-sample settings by generating new feature vectors on divergent Geodesic surfaces in the pre-shape space. A controllable divergence factor $\boldsymbol{\gamma}$ is introduced to perturb the interpolation weights $\bm{\vec{\beta}}$, with $\sigma$ regulating the divergence magnitude to enable Geodesic extrapolation and increase feature diversity. The dual feature selection mechanism combines distance-based outlier pruning with diversity-guided representative selection to reduce the influence of unreliable candidates and retain diverse augmented feature vectors for downstream learning. Extensive experiments across multiple small-sample benchmarks demonstrate the effectiveness of the proposed method with different feature extractors and classifiers. Visualization and parameter analyses further characterize the generated feature representations and the influence of augmentation settings on classification performance.

Although the FADGS-PSS has achieved remarkable success in small-sample feature augmentation, its performance is still constrained by the assumption that the data distribution conforms to the Geodesic surface. Future work will focus on exploring how to extend feature augmentation from the current pre-shape space to higher-dimensional manifold spaces to handle more complex feature structures. Meanwhile, we will also investigate how to seamlessly integrate the FADGS-PSS into more deep learning paradigms and explore its application potential beyond image classification, including other vision tasks such as object detection and segmentation, as well as non-image tasks such as time-series forecasting and material property prediction.

% Bibliography entries are numbered in first-citation order.

% Optional author-provided information, inactive in this format-only copy.
% \section*{CRediT authorship contribution statement}
% \textbf{Gan Hu:} Conceptualization, Investigation, Writing -- original draft.
% \textbf{Yuexing Han:} Methodology, Writing -- review and editing, Funding acquisition.
% \section*{Declaration of competing interest}
% The authors declare that they have no known competing financial interests or personal relationships that could have appeared to influence the work reported in this paper.
% \section*{Data and code availability}
% The experimental code is available at \url{https://github.com/hg18855467337-del/FADGS-PSS}.
% The funder had no role in the study design, data collection, analysis or interpretation, preparation of the manuscript, or the decision to submit the article for publication.

\bibliographystyle{elsarticle-num}
\bibliography{references}
\end{document}